\documentclass{article}

\PassOptionsToPackage{table}{xcolor}
\usepackage{dilab_arxiv}

\usepackage{booktabs}
\usepackage{multirow}
\usepackage{tabularx}
\usepackage{algorithm}
\usepackage{algpseudocode}
\usepackage{pifont}

\newcommand{\cmark}{\ding{51}}
\newcommand{\xmark}{\ding{55}}

\title{Superhuman AI for real-world multiplayer poker}
\runningtitle{Superhuman AI for real-world multiplayer poker}
\date{\today}

\paperlogo{\includegraphics[height=1.5cm]{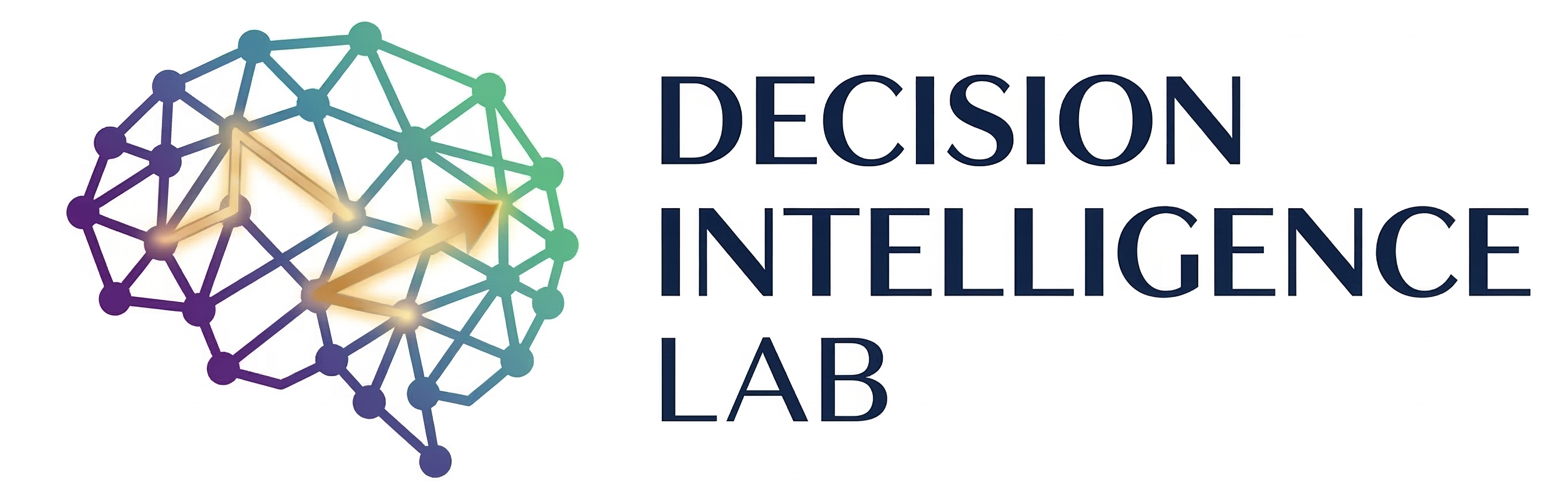}}

\author{
  Boning Li$^{1}$ and Longbo Huang$^{1\,\text{\faEnvelope}}$
  \\[0.3em]\normalfont
  $^1$Institute for Interdisciplinary Information Sciences, Tsinghua University
  \\
  \text{\faEnvelope}\ Correspondence: longbohuang@tsinghua.edu.cn
}

\begin{document}
\maketitle
\thispagestyle{fancy}

\begin{abstract}
Poker is a popular game and a long-standing artificial intelligence benchmark for imperfect-information games. Earlier systems defeated top professionals at multiplayer poker only at a fixed setting of stacks and rules, whereas real tables vary in both. We introduce AlphaBelief, the first artificial intelligence to beat top professionals at multiplayer poker with varying stacks and rules. AlphaBelief uses one model trained solely by self-play on one server without human game data, computing every decision in real time at the table. Over 12,000 hands across three rule variants with stacks redrawn every hand, two top-100 professionals each faced five AlphaBelief copies and together lost an estimated $97 \pm 38$ milli-big-blinds per hand. A single self-play model with real-time search thus supports superhuman play across changing multiplayer poker tables.

\textbf{\textcolor{red}{Website:}} \url{https://www.alphabelief.com}\\
\textbf{\textcolor{red}{Code:}} \url{https://github.com/lbn187/AlphaBelief}
\end{abstract}

\section{Introduction}

\begin{figure}[!ht]
\centering
\includegraphics[width=\textwidth]{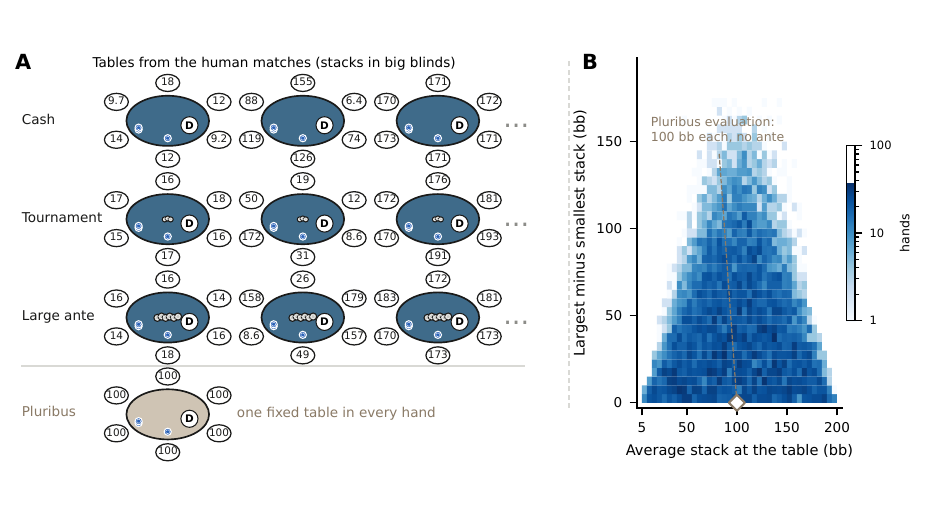}
\caption{\textbf{Tables in the human matches and the Pluribus evaluation.} (\textbf{A}) Example human-match tables under the three rule variants. Numbers show stacks in big blinds. Chips mark the blinds, which two players post, and the antes, paid into the pot before the deal. D marks the dealer. (\textbf{B}) The 12,000 match tables by average stack and the difference between the largest and smallest stacks. Color gives the number of hands in each bin. The fixed Pluribus evaluation table, with 100 big blinds per player and no ante, is one point on this plane.}
\label{fig:framework}
\end{figure}

\noindent
Poker has long stood as the artificial intelligence (AI) benchmark for imperfect-information games, where players cannot see others' private cards \cite{billings1998poker,billings2002challenge,bowling2015heads}. DeepStack \cite{moravvcik2017deepstack} and Libratus \cite{brown2018superhuman} defeated professionals at two-player no-limit poker. Pluribus \cite{brown2019superhuman} matched that feat in six-player play. In those matches, every hand began with the same stack sizes and rules. Real-world poker differs (Fig.~\ref{fig:framework}). Chip stacks may change after every hand. Players encounter countless table configurations during play. Varying stacks and rules demand a distinct strategy per table, making separate offline computations for every configuration infeasible. An AI must instead adapt its play to the configuration it encounters, and poker rules limit the time for each decision, typically to a few tens of seconds at most in practice.

We present AlphaBelief, the first AI to defeat top professionals at multiplayer poker with varying stacks and rules. Its single model learns through self-play without human game data. During play, it computes every decision from that model within the 30-second limit on one desktop workstation. Over 12,000 hands across three rule variants with stacks redrawn every hand, AlphaBelief played two professionals ranked in the Global Poker Index top 100 in 2025 and 2026. AlphaBelief won a statistically significant $97 \pm 38$ milli-big-blinds per hand (mbb/hand, thousandths of a big blind per hand, mean $\pm$ one standard error).

\section{Multiplayer poker with varying tables}

Multiplayer poker changes what a strategy can guarantee. In two-player zero-sum games, where one player's gain equals the other's loss, a Nash equilibrium is a set of strategies, one for each player, where nobody gains by deviating alone \cite{nash1951non}. Playing an equilibrium guarantees at least the game's expected value against any opponent. In games with three or more players, equilibrium strategies no longer provide this guarantee in general. Different equilibria can give different payoffs, and combining strategies from distinct equilibria can fail to form an equilibrium. No efficient general method is known for computing an equilibrium in multiplayer games \cite{daskalakis2009complexity}. AlphaBelief therefore seeks a strategy that beats elite human professionals.

Pluribus \cite{brown2019superhuman}, the earlier superhuman multiplayer poker AI, was built and evaluated for a single six-player cash table. There, every player starts each hand with 100 big blinds. Real tables feature short or deep stacks that are often unequal across players, altering correct play. Short-stacked players often move all-in early, betting all their chips. Deep stacks leave room for later wagers.

Game rules also alter correct play. Rules set what each seat puts into the pot before the deal. Tournaments add antes, payments into the pot before the deal that enlarge the shared pot before anyone acts \cite{li2026icm}. The larger pot encourages entering the hand more often. Far more hands then reach post-flop with three or more active players contesting the pot.

\looseness=-1 Prior superhuman poker AIs Libratus and Pluribus \cite{brown2018superhuman,brown2019superhuman} shrink the game through abstraction, which groups similar situations together \cite{gilpin2007potential,johanson2013evaluating,ganzfried2014potential}. Those agents then compute a fixed strategy for the whole game ahead of time, called the blueprint. Each blueprint assumes one configuration of stacks and rules. For a six-player cash game with 100 big blinds per player, computing the Pluribus blueprint took 8 days on a 64-core server, totaling 12,400 CPU core-hours \cite{brown2019superhuman}. Before the flop, Pluribus plays directly from that blueprint. In the later rounds, its real-time search uses the blueprint to value play beyond its lookahead \cite{brown2018depth,brown2019superhuman}. Once stacks or rules change, following the original table's blueprint is no longer appropriate, already in the first betting round (figs. S2 and S3).

\begin{figure}[!ht]
\centering
\includegraphics[width=\textwidth]{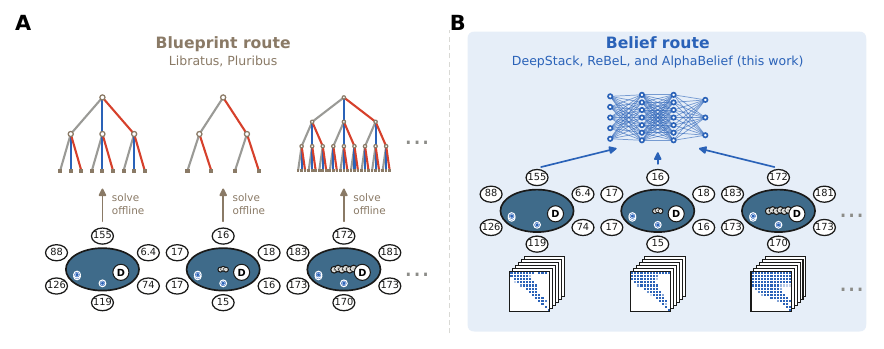}
\caption{\textbf{Two routes to superhuman poker.} (\textbf{A}) The
blueprint route (Libratus, Pluribus) solves one table configuration offline
into a blueprint strategy. (\textbf{B}) The belief route (DeepStack, ReBeL, and AlphaBelief)
learns a value network that takes the table and the players' hand ranges as inputs. Both routes search in real time during play.}
\label{fig:prior}
\end{figure}

Stacks vary across seats and change every hand, and rules vary from game to game. The configurations cannot feasibly be listed and precomputed one by one (Fig.~\ref{fig:prior}A). AlphaBelief addresses this problem by computing a strategy in real time for the configuration in play.

\section{Cost of the multiplayer belief route}

During a hand, each player's actions reveal information about their cards. Given the actions so far, a range weights every hand a player could hold by how consistent that hand is with those actions. Together, the players' ranges form the beliefs about their hidden cards. A value network over beliefs removes the dependence on a single configuration. DeepStack and ReBeL \cite{moravvcik2017deepstack,brown2020combining} introduced this type of network for two-player poker (Fig.~\ref{fig:prior}B). The network takes the players' beliefs and the situation at the table, including the stacks and the pot, as input. From those inputs, it returns the value of every hand each player could hold. Because the input includes the stacks and the rules, one trained network can serve a wide range of different stack depths and rule variants.

The value network also makes search feasible under the time limit at the table. Poker rules limit the thinking time for each decision, typically to tens of seconds, and our matches allowed 30 seconds. Early in a hand, searching to the end of the hand within that time is infeasible, so search looks ahead only a limited depth and calls the value network to value play beyond its lookahead. This depth-limited solving computes the strategy for the current table during the hand. More players make the search tree for one decision deeper and far larger, and each situation carries beliefs about more players. Every decision therefore demands far more computation in the same time budget at the table.

Yet the belief route has so far been taken only in two-player poker. The authors of Pluribus judged this route ``extremely expensive'' and noted that it ``becomes even more expensive as the amount of hidden information or the number of players grows'' \cite{brown2019superhuman}. Three factors set the cost of training such a value network for multiplayer poker with varying tables.

(i) Generating each training example is expensive. Every example is the answer to a depth-limited subgame. Such a subgame starts from one situation and looks ahead a limited depth. Training solves that subgame by running counterfactual regret minimization (CFR) \cite{zinkevich2007regret,tammelin2015solving,brown2019solving}, the predominant algorithm for solving large imperfect-information games. CFR refines the strategy gradually over hundreds of iterations. In a full-tree CFR solve, each iteration visits every node of the subgame, meaning every sequence of visible actions. It updates the strategy for every hand of every player. A six-player subgame for one betting round contains thousands of nodes. At each node, the solver carries a belief over more than 1,000 possible hands of every active seat. One iteration updates millions of numbers, and a solve runs hundreds of iterations. Adding players enlarges this calculation. Each added player can call, raise, or fold in turn, so a betting round takes more actions to finish. The subgame therefore reaches much deeper and contains many more nodes.

(ii) Conventional training retains one example from each solve. Each solve computes values at every node of the subgame across hundreds of intermediate strategies. Yet it saves only one training example, the value at the subgame's starting situation. The hundreds of intermediate strategies contribute to the final strategy, but their belief states are not retained as training examples.

(iii) Training requires a large amount of data. Accurate play demands that the network cover a large input space, combining every situation with every belief the players may hold. A multiplayer network must cover beliefs for six seats instead of two, a wide range of stacks at every seat, and many rule settings. Beliefs in self-play depend on the current strategy. Improving strategies shift those beliefs and require fresh examples.

Even for two players, this route consumed about one to two million CPU core-hours per system, and ReBeL used about 100,000 GPU-hours in addition (table S1). Each added player enlarges every subgame and adds a belief to every input. Varying stacks and rules multiply the situations the network must cover. No published system had trained one belief-conditioned value network for multiplayer poker, even at a single configuration of stacks and rules, let alone many others.

\begin{figure}[!t]
\centering
\includegraphics[width=0.72\textwidth]{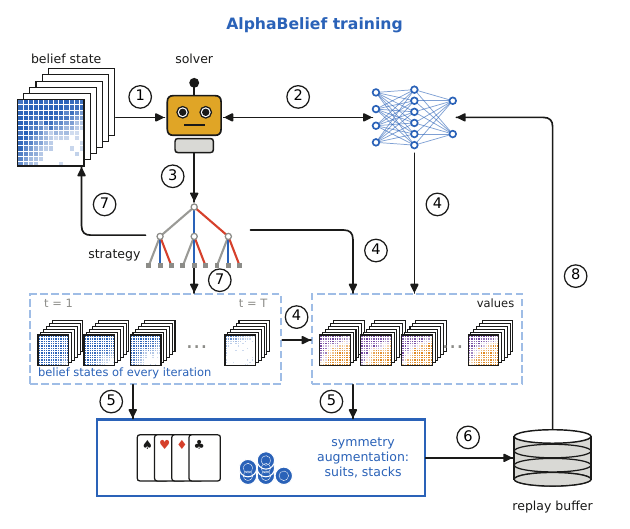}
\caption{\textbf{Training of AlphaBelief with trajectory harvesting.} Each continuation solve plays two roles: it values the belief states inherited from the preceding solve, and it generates new belief states for the following solve. Circled numbers mark the eight steps. \ding{172} The solver builds the subgame from the current belief state and runs CFR. \ding{173} The value network evaluates the subgame leaves on every iteration. \ding{174} The iterations are averaged into a strategy. \ding{175} This average strategy is held fixed to value the inherited belief states, with the value network at the leaves. \ding{176} Symmetry augmentation multiplies the resulting examples. \ding{177} The examples enter the replay buffer, which retains the most recent ones. \ding{178} At the selected next situation, the belief states left by every iteration are harvested and passed to the next solve as play advances there. \ding{179} The value network trains on the replay buffer.}
\label{fig:training}
\end{figure}

\section{Description of AlphaBelief}

AlphaBelief takes the belief route and lowers both the training cost and the real-time search cost (Fig.~\ref{fig:training}). One value network takes the rule variant, the situation at the table, and the players' beliefs as input, so it serves a wide range of tables and no configuration requires its own offline computation. Trajectory harvesting makes this network affordable to train. Each training solve refines its strategy over hundreds of iterations, and every iteration leaves behind a different set of beliefs. Instead of keeping one example per solve, AlphaBelief turns the beliefs of all these iterations into examples, yielding hundreds of examples per continuation solve. Training ran on one server with 112 CPU cores and four GPUs in 90 days, at most about one sixth of the CPU core-hours estimated for DeepStack and one twelfth of the GPU-hours estimated for ReBeL (table S1). At the table, AlphaBelief discards clearly inferior options before searching and spreads the search across processor cores and the GPU. Every multiplayer decision in the matches then always finished well within the 30-second limit on a single desktop workstation.

AlphaBelief operates in training and inference stages, learning entirely through self-play without human game data. Given the rule, the current situation, and the players' beliefs, the network returns a vector of hand values for each player. This vector gives an expected payoff for every possible private hand. During play, inference uses the trained network to compute a strategy in real time. At each decision, it builds and solves a depth-limited subgame of nearby future actions. It queries the value network where that tree stops to estimate the values at the leaves of its lookahead.

\section{Self-play training with trajectory harvesting}

AlphaBelief trains its multiplayer value network through self-play (Fig.~\ref{fig:training}). Each self-play hand starts at a fresh table. We draw a rule from the rule set and draw the starting chip stacks at random to cover both nearly equal and widely unequal stacks. Play then reaches a situation defined by the public table state and current beliefs about each player's cards. From this situation, the solver builds a depth-limited subgame ending with the current betting round. An iterative game-solving algorithm, CFR, runs for $T$ iterations, equal to 400 in our setting, and queries the value network where the subgame stops. Averaging across all $T$ iterations returns the average strategy for the current subgame.

A single search generates more training information than its final strategy reveals. Suppose a self-play hand reaches the flop after a sequence of bets. During the preceding search the solver revised its strategy $T$ times. Each revision implies a different set of hands that the players might hold after those same bets. The public situation is unchanged, but the beliefs about the hidden cards differ. Early iterations typically act close to uniformly at random and leave broad beliefs. Late iterations typically leave sharp beliefs. Because real-time search at the table also starts from nearly uniform play, the value network encounters similarly varied beliefs during a match.

Training on all $T$ belief sets would require solving the continuation of the hand $T$ times. In our method, the next solve, at a situation usually sampled from the solved strategy, computes one continuation strategy that we hold fixed as a reference to evaluate all $T$ belief sets. Fixed-reference evaluation costs far less than $T$ separate solves and yields $T$ examples per continuation solve.

We call this procedure trajectory harvesting. The targets are approximate because the best continuation strategy can itself depend on the beliefs.

Symmetry augmentation multiplies each harvested example. Card suits are interchangeable \cite{gilpin2007lossless}, so permuting the four suits produces another valid situation. Decisions also depend on relative chip amounts. A stack of 60 behind a pot of 40 poses nearly the same problem as 120 behind 80. Rescaling all chips by a common factor generates more examples and teaches the value network to treat stack depth continuously. We evaluate all $T$ retained belief sets under the reference strategy, augment the resulting examples, and store them for training the neural network.

The value network trains continuously on stored examples as self-play generates hands. Training ran for 90 days on one server with 112 CPU cores and four GPUs.

\section{Real-time search at the table}

Search turns value-network estimates into actions at the table, as in AlphaGo and its successors \cite{Silver2016,RePEc:nat:nature:v:550:y:2017:i:7676:d:10.1038_nature24270,doi:10.1126/science.aar6404}. Before every decision, search builds a depth-limited game tree. The value network evaluates the leaf positions, and CFR solves the tree. The solver computes a strategy for every private hand the acting player could hold, then picks an action for the dealt cards. Solving all hands together accounts for what each action reveals to the opponents.

\begin{figure}[!ht]
\centering
\includegraphics[width=\textwidth]{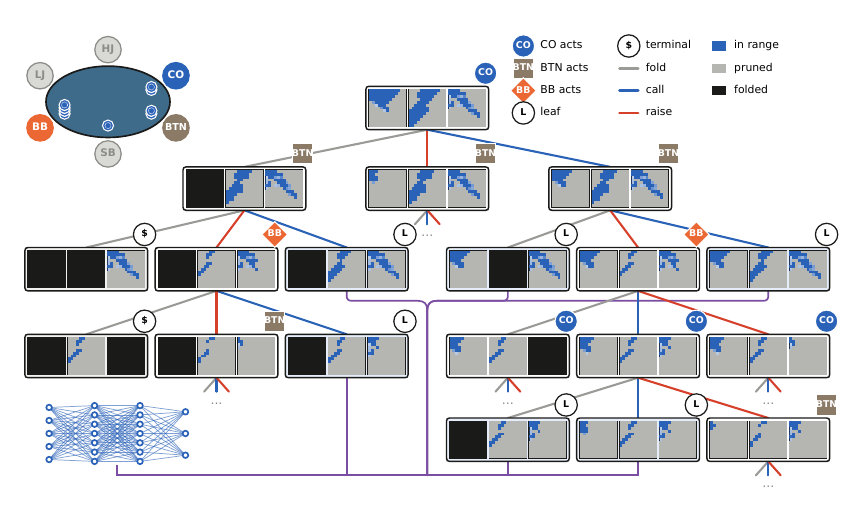}
\caption{\textbf{Search at the table.} The example is a 100-big-blind cash game before the flop. The cutoff (seat before the dealer) has raised, the button (the dealer) has called, the small blind has folded, the big blind has reraised, and the cutoff is to act (top left). The small blind and big blind are the two seats to the left of the dealer, and they post the blinds. AlphaBelief solves a game tree of limited depth for this decision. Each box is a situation and shows the beliefs about the hands of the three remaining players. Gray marks hands for which the action was pruned because its estimated value is too low. The value network evaluates the positions where the tree stops.}
\label{fig:search}
\end{figure}

Real-time play imposes a strict time limit on search at the table (Fig.~\ref{fig:search}). Multiplayer trees grow far deeper and larger than two-player trees, yet the solver must finish while opponents wait. Two techniques provide the speed. Before the solve, expected-value-based pruning \cite{brown2015regret,li2025efficient} removes low-payoff hand-action pairs that fall outside good play. During the solve, a parallel CFR solver \cite{li2026real} distributes calculations across processor cores and the GPU. Together, pruning and parallel solving return every decision within the 30-second limit on one NVIDIA DGX Spark workstation.

Real-time solving also copes with unplanned opponent bet sizes. When an opponent makes a bet absent from our lookahead tree of planned future actions, the search inserts the exact bet and solves the updated tree by nested subgame solving \cite{burch2014solving,moravcik2016refining,brown2017safe}.

\section{Experimental evaluation}

We evaluated AlphaBelief against elite poker professionals Renji Mao and Lei Yu. Both hold World Series of Poker gold bracelets, among poker's most prestigious honors, and ranked in the Global Poker Index top 100 during 2025 and 2026, peaking at 12th and 37th, respectively. Following Pluribus \cite{brown2019superhuman}, one human faced five AlphaBelief copies at a six-player table. The copies shared the model but not their private cards or search computations, and each played to maximize its own winnings. AlphaBelief had 30 seconds per decision, and the professionals up to 10 minutes.

Each professional played 2,000 hands under each of three rule variants, totaling 12,000 hands. The variants differed in the ante, comprising a zero-ante cash game, a tournament-style game with a one-big-blind total ante, and a large-ante game with a six-big-blind total ante. Before the matches, we randomly drew a fresh table for every hand, with starting chip stacks from 5 to 200 big blinds. Within each variant, we ordered the hands by the professional's increasing stack size (fig. S1), to avoid abrupt changes in stack depth. Professionals competed for a \$15,000 prize pool divided partly by performance. AlphaBelief used one model throughout.

AlphaBelief defeated the professionals. We report win rates in milli-big-blinds per hand (mbb/hand), the standard unit in poker research \cite{moravvcik2017deepstack,brown2018superhuman,brown2019superhuman}. Because poker has high luck variance, we evaluated matches with the action-informed value assessment tool (AIVAT) \cite{zinkevich2006optimal,burch2018aivat}, which reduces card-luck variance without biasing the estimate.

\begin{figure}[!t]
\centering
\includegraphics[width=\textwidth]{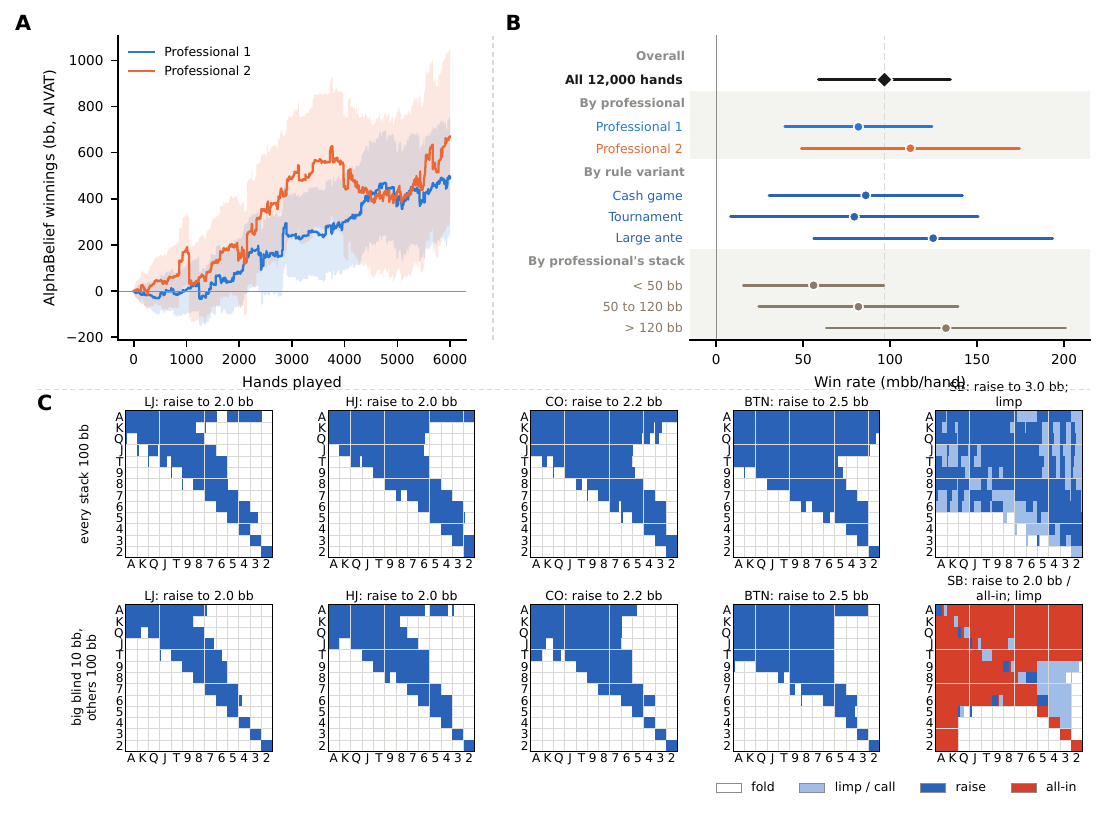}
\caption{\textbf{Performance against two top-100 professionals and stack-dependent opening strategies.} (\textbf{A}) Cumulative AIVAT-adjusted winnings of AlphaBelief in big blinds over 6,000 hands against each professional in chronological order, equal to the combined winnings of the five copies and the professional's loss. (\textbf{B}) Win rate in mbb/hand overall, by professional, by rule variant, and by starting stack. Pointwise bands and bars show one standard error. The dashed line marks the overall win rate. (\textbf{C}) Cash-game opening strategies by position after earlier folds, with 100 big blinds at every seat (top) versus 10 in the big blind and 100 elsewhere (bottom). Each 13 by 13 grid holds the 169 starting-hand types: pairs on the diagonal, suited hands in the upper-right triangle, and offsuit hands in the lower-left triangle. Each cell is colored proportionally for fold (white), call (light blue), raise (blue), and all-in (red).}
\label{fig:human}
\end{figure}

Under this evaluation, the professionals lost $97 \pm 38$ mbb/hand to AlphaBelief. This margin is statistically significant (one-tailed $z$-test, $P = 0.005$, Fig.~\ref{fig:human}). The result pools both professionals. Each professional's loss equals the combined winnings of the five copies.

AlphaBelief achieved a positive estimated win rate across every stack-depth range, rule variant, and individual professional. The rule variants test distinct skills because they change how play unfolds post-flop. In our cash-game matches, two players contested 87 percent of the flops that saw post-flop betting (table S3). By comparison, the hands released with Pluribus \cite{brown2019superhuman} come from a cash game where Pluribus faced five humans with all stacks fixed at 100 big blinds. Two players contested 90 percent of such flops in those hands. Among large-ante hands with post-flop betting, 39 percent began the flop with four or more players. In our evaluations, AlphaBelief achieved its highest estimated win rate in this large-ante game.

To see how AlphaBelief adapts to these differing conditions, we examined its opening strategy for every starting hand across many distinct tables and stack depths. The cash game and the large-ante game require very different strategies because the large ante puts far more chips in the pot before the cards are dealt, so players enter much more often, mostly by limping (figs. S2 and S3). Even a single opponent's stack alters play across the table. Comparing a cash game where all six seats hold 100 big blinds against one where the big blind holds just 10 reveals a clear shift (Fig.~\ref{fig:human}C). A short-stacked big blind can defend easily and often ends up all-in, which makes the earlier positions' borderline opening hands less profitable. Consequently, a strategy fixed for one table fails to fit the next one at all.

\section{Conclusions}

AlphaBelief combines a single self-play value network with real-time search to outperform elite professionals in multiplayer poker across a distribution of starting stacks and rules. Earlier superhuman poker AIs each played a fixed table. Real play shifts chip stacks every hand and spans several rule sets, with each configuration requiring its own strategy. Trajectory harvesting supplies hundreds of training targets per self-play continuation solve. In real-time play, pruning and parallel computation keep multiplayer search within the decision-time limit. Across three rule variants and wide-ranging stacks, AlphaBelief defeated two top-100 professionals by a statistically significant margin. These results extend the belief route from two-player poker to multiplayer play over varied initial conditions. More broadly, reusing intermediate search computations may help train decision-making systems in other imperfect-information multiplayer games \cite{meta2022human,doi:10.1126/science.add4679}.

\bibliography{references}
\bibliographystyle{dilab_ref}
\makeappendixtoc

\appendix
\setcounter{figure}{0}
\setcounter{table}{0}
\setcounter{equation}{0}
\renewcommand{\thefigure}{S\arabic{figure}}
\renewcommand{\thetable}{S\arabic{table}}
\renewcommand{\theequation}{S\arabic{equation}}

\section{Rules of poker}

This paper studies six-player no-limit Texas hold'em, the form of poker that Pluribus played \cite{brown2019superhuman}. A hand plays out as follows. Before the deal, the small blind and big blind post half a big blind and one big blind. We express all chip quantities in big blinds (bb). Each player then receives two private cards. Play proceeds through up to four betting rounds. Players conduct the first round (pre-flop) with no public cards on the table. Next, three public cards (the flop) appear face up, followed by a fourth (the turn) and a fifth (the river). A betting round follows each of these deals.

On each turn to act, a player may fold, which surrenders the hand, or check or call. The player may also bet or raise any amount from the minimum raise up to all the chips in front of them. Committing all remaining chips puts a player all-in. If all players except one fold, the sole remaining player wins the pot. Otherwise, the active players after the river reveal their private cards at a final comparison called the showdown. The player who forms the best five-card hand from their two private cards and the five public cards wins the pot. When a player is all-in for fewer chips than others have bet, the excess forms a side pot that only its contributors can win. The main pot goes to the best hand among all players with a stake in it. Tied hands split the pot they contest. The game takes no rake or fee from the pot, so it is zero-sum. Every hand forms an independent episode with fresh starting stacks for every seat, and chips never carry over to the next hand.

People play forms of no-limit hold'em that differ in the money placed in the pot before any card is dealt. Every form posts the two blinds. Forms vary in the ante, a payment collected from the table in addition to the blinds. The ante ranges from zero in a standard cash game to a full big blind from every seat in large-ante games. Modern tournaments fall in between, with a total ante of one big blind that the big blind posts for the table. We call the family of these structures the rule set $\mathcal{R}$. A rule $r \in \mathcal{R}$ fixes the blinds of a hand and a total ante of $A_r \in [0, 6]$ big blinds. The blinds and antes produce a pot of $1.5 + A_r$ big blinds before any action. We draw the rule of every self-play hand from $\mathcal{R}$, so training covers the whole rule set, and the value network receives the rule as one of its inputs, so one network serves every rule.

Our human matches used three rules from $\mathcal{R}$. The first two are the cash game with no ante and the tournament-style structure with a total ante of one big blind. We use the tournament-style name because every hand of our matches was independent and the variant reproduces the ante structure of tournament play. The third is the large ante with a total ante of six big blinds. Before any action, the three rules create pots of 1.5, 2.5, and 7.5 big blinds. The three rules share identical betting rules, and a single model played all of them.

\section{Poker terms used in the paper}

A button marks the \emph{dealer} position. The two seats directly to the left of the dealer are the \emph{small blind} and the \emph{big blind}. They post the \emph{blinds} before the deal, paying half a big blind and one big blind. The big blind is the unit for all chip amounts. Acting in order, the remaining seats are the \emph{lojack}, the \emph{hijack}, the \emph{cutoff}, and the \emph{button}, or dealer. Game rules may also collect an \emph{ante}, an extra pre-deal payment from the table.

A player holds a \emph{stack}, which consists of the chips in front of them. Bets accumulate during the hand to form the \emph{pot}. \emph{Stack depth} measures a stack in big blinds. A player goes \emph{all-in} by betting the whole stack. Players \emph{limp} when they enter the pot before the flop by paying only the big blind. We report win rates in \emph{milli-big-blinds per hand}, thousandths of a big blind won per hand. In these units, 100 milli-big-blinds per hand equals ten big blinds won per hundred hands played.

Each player receives two private cards from a 52-card deck, yielding 1,326 possible two-card hands. Play spans up to four \emph{betting rounds}. During the opening \emph{pre-flop} round, players act using only private cards. The dealer then places three shared cards, the \emph{flop}, face up. After further betting, a fourth shared card, the \emph{turn}, appears. More betting precedes a fifth shared card, the \emph{river}. In any round, a player may fold to forfeit the hand, or check or call to match the current bet. Players may also bet or raise any amount up to their stack. The hand ends when all players except one fold, or at a \emph{showdown} where remaining players compare hands.

\section{Hardware}

We trained the model on a single server equipped with 112 CPU cores and four NVIDIA A100 GPUs. Three of these GPUs generated self-play data while the fourth GPU simultaneously trained the value network. We trained the deployed value network on self-play data generated between March and June 2026. Table~\ref{tab:cost} lists upper bounds of about 240,000 CPU core-hours and 8,600 GPU-hours. These bounds count every hour of the 90 days as fully used on all cores and GPUs.

\begin{table}[!ht]
\centering
\caption{\textbf{Reported offline computational resources and initial-state scope of superhuman poker systems.} Check marks indicate that a single trained system was reported to support variation in the corresponding initial condition. Resource figures are reconstructed from the authors' reports, with Libratus and ReBeL figures estimated. The Pluribus figure is for a blueprint at one stack and rule setting. The systems differ in hardware and era, so the figures are not directly comparable.}
\label{tab:cost}
\small\setlength{\tabcolsep}{3pt}
\begin{tabular}{@{}lcccrr@{}}
\toprule
System & Players & Variable stacks & Variable rules & CPU core-hours & GPU-hours \\
\midrule
DeepStack \cite{moravvcik2017deepstack} & 2 & \xmark & \xmark & $\sim$1,500,000 & $\sim$4,400 \\
Libratus \cite{brown2018superhuman} & 2 & \xmark & \xmark & $\sim$3,000,000 & 0 \\
ReBeL \cite{brown2020combining} & 2 & \cmark & \xmark & $\sim$1,000,000 & $\sim$100,000 \\
Pluribus \cite{brown2019superhuman} & 6 & \xmark & \xmark & $\sim$12,400 (one blueprint) & 0 \\
\rowcolor{blue!8}\textbf{AlphaBelief (this work)} & 6 & \cmark & \cmark & $\sim$240,000 & $\sim$8,600 \\
\bottomrule
\end{tabular}
\end{table}

During the human matches, a single NVIDIA DGX Spark workstation ran all five copies of AlphaBelief at a table. This machine contains one GB10 Grace Blackwell superchip with 20 Arm CPU cores and 128 GB of memory shared between the CPU and the GPU. The same workstation also served the web interface through which the professionals played. It computed every decision within the 30-second limit. We neither precomputed nor cached any decision between hands.

\section{Experimental setup and participants}

We evaluated AlphaBelief against two professional poker players, Renji Mao and Lei Yu. Both specialize in no-limit Texas hold'em and have won World Series of Poker gold bracelets, among the most prestigious honors in poker. Mao won bracelets in 2023 and 2025, and Yu won one in 2024. The Global Poker Index ranked both among the top 100 players in the world in 2025 and 2026. Mao reached a peak ranking of 12th, and Yu also reached a peak ranking of 37th place.

Our results refer to these participants as Professional 1 and Professional 2. We assigned these labels to the two players in an undisclosed order. Before play, we informed both players that they faced five copies of a single AI. We also told them that the AI neither adapted to them nor knew their identity. Both participants gave written informed consent, and the ethics committee of the authors' institution approved the study.

One human and five independent copies of AlphaBelief played each hand at a six-player table. Previous work evaluated Pluribus in this same format \cite{brown2019superhuman}. The five AlphaBelief copies share only their model weights. Each copy runs its own search with no access to the private cards or internal computations of the other copies. Each copy plays to maximize the chips of its own seat. AlphaBelief's strategy does not depend on the identity of its opponents. The same frozen network parameters and search settings served all 12,000 hands of the human matches.

Each hand used one of the three rules that the matches took from the rule set $\mathcal{R}$ defined in the ``Rules of poker'' section. Each professional played 6,000 hands divided equally among these variants. This total comprised 2,000 hands in the cash game, 2,000 in the tournament-style structure, and 2,000 in the large-ante game. We ran the matches remotely through a web interface between September 5 and November 4, 2026. The professionals chose when to play and for how long. They could also freely switch among the three rule variants at any time throughout the matches.

Every hand formed an independent episode with fresh starting stacks. For each hand, we drew the professional's seat uniformly at random, and the game engine randomly dealt the private and public cards. We provide the match hand histories as supplementary data.

Before the matches began, we generated the starting stacks for all hands separately for each professional and each rule variant. For each hand, we first drew two bounds $X$ and $Y$ independently and uniformly from $[5, 200]$ big blinds. We then drew six starting stacks independently and uniformly from $[\min(X, Y), \max(X, Y)]$ and rounded each value to 0.01 bb. The first drawn value became the professional's stack, and the remaining five went to the copies of AlphaBelief. This two-step draw produces tables with six similar stacks when $X$ and $Y$ are close. When $X$ and $Y$ are far apart, the procedure yields tables where stacks differ widely.

Within each rule variant, we sorted the 2,000 pre-generated hands in increasing order of the professional's own starting stack. The matches then followed this sorted sequence. A hand that was issued but not completed, for example when the player left the table or the server restarted, was replaced by a freshly drawn table appended to the sequence. These interruptions came from connection and server events unrelated to the cards or the play, so the completed hands remain a random sample from the same table distribution. Each professional therefore began a variant with the shortest stacks and progressed gradually toward the deepest stacks. Such a schedule avoided sudden switches between short-stacked and deep-stacked play between consecutive hands. A professional could interleave the three variants freely. The chronological sequence of a professional's hands thus consists of three ascending stack sequences interleaved at the professional's discretion.

Each professional had up to 10 minutes per decision. If the player took no action within this limit, the system automatically folded the hand. No hand was folded by this rule during the matches. AlphaBelief had 30 seconds per decision to run CFR on the current subgame. When that limit expired, AlphaBelief acted according to its current average strategy instead.

\looseness=-1 We distributed a \$15,000 prize pool between the two professionals, guaranteeing each \$5,000. The remaining \$5,000 depended on the difference between their win rates against AlphaBelief, adjusted with the action-informed value assessment tool (AIVAT, see the ``Variance reduction with AIVAT'' section), measured in mbb/hand. A player exceeding the other's win rate by at least 100 mbb/hand won the entire \$5,000. Let $X$ denote the win-rate difference in mbb/hand. For smaller differences, the higher-scoring player received $\$2{,}500 + 25X$ and the other received $\$2{,}500 - 25X$. Because the bonus depended on relative performance, a professional could earn it even with a negative win rate against AlphaBelief. Both professionals knew this rule before play began. During the matches, each professional saw only the raw chip outcomes of their own hands, and neither saw AIVAT-adjusted results or the other professional's running results until the matches ended.

\section{Variance reduction with AIVAT}

The dealt cards dominate the outcome of any single poker hand. In six-player no-limit hold'em with stacks up to 200 big blinds, the chip outcome per seat has a standard deviation near 15 big blinds per hand. Over 12,000 hands, the raw win rate therefore has a standard error of about 140 mbb/hand, where mbb/hand denotes thousandths of a big blind per hand. Detecting a true edge of 50 to 100 mbb/hand from raw chip counts at two standard errors requires roughly 100,000 to 400,000 hands. Such a sample far exceeds what humans can play in a controlled experiment.

The action-informed value assessment tool (AIVAT) \cite{burch2018aivat} subtracts a luck correction from the raw chip outcome of each hand. At every chance event, such as the deal of private or public cards, the method compares the realized value with the expected value across all possible outcomes at that point. The method also makes this comparison at every AI decision across its randomized action choices. Both steps rely on estimated values of game states. For example, the method offsets the luck of being dealt a strong hand by subtracting the expected advantage of holding that hand.

We know the probabilities of card deals and of the AI's own actions, so each correction has an expected value of zero. The resulting win-rate estimate stays unbiased regardless of the quality of the value estimates. Accurate value estimates cancel most of the variance. The correction uses the action probabilities that AlphaBelief recorded during play. Following Pluribus \cite{brown2019superhuman}, we apply AIVAT to reduce the variance of our evaluation.

Let $z$ denote the terminal history of a hand, and let $u(z)$ denote the chips that AlphaBelief's seats win at $z$. We write $\mathcal{C}(z)$ for the set of prefixes of $z$ where chance acts. These chance events deal the private cards and the public flop, turn, and river cards. Similarly, $\mathcal{D}(z)$ denotes the set of prefixes where a copy of AlphaBelief acts. At any prefix $h$ in either set, $a_h$ is the action actually taken along $z$. For any action $a$ available at $h$, $\hat{V}(h a)$ estimates the expected outcome from the resulting history $h a$. The probability $P(a \mid h)$ of taking action $a$ at $h$ comes from the card-dealing rule for chance and from the recorded action probabilities for AlphaBelief. Using these quantities, we compute the AIVAT estimate of the hand as
\begin{equation}
\hat{u}(z) = u(z) - \sum_{h \in \mathcal{C}(z) \cup \mathcal{D}(z)} \Big[ \hat{V}(h a_h) - \sum_{a} P(a \mid h)\, \hat{V}(h a) \Big].
\label{eq:sm-aivat}
\end{equation}

Each bracket in this sum subtracts the expected value under the known probabilities from the realized value estimate. Each bracket therefore has conditional mean zero given $h$. Because these conditional means vanish, the estimator remains unbiased for the expected outcome regardless of the quality of $\hat{V}$. An accurate $\hat{V}$ removes most of the variance. AlphaBelief's value function supplies these value estimates. We report win rates and standard errors as the mean and standard error of $\hat{u}$ across hands. The human's loss equals this win rate.

Our standard errors treat individual hands as independent. When we order the adjusted outcomes chronologically for each professional, the autocorrelation stays below 0.03 in absolute value at every lag from 1 to 10. The matches span 79 sessions, with each session defined as a run of play separated from the next by more than one hour. We also apply a block bootstrap with 20,000 replicates that resamples whole sessions within each professional and averages the two professionals' hand-weighted means. This bootstrap yields a standard error of 31 mbb/hand for the overall win rate, which does not exceed the 38 mbb/hand obtained under the standard independence assumption.

\begin{figure}[!ht]
\centering
\includegraphics[width=\textwidth]{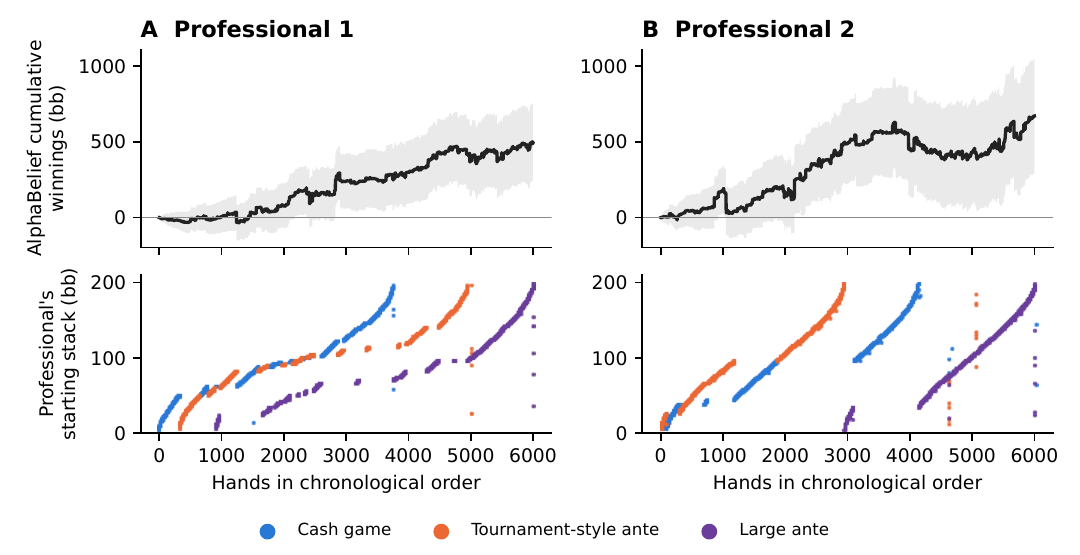}
\caption{\textbf{Chronology of the matches.} (\textbf{A}) Professional 1 and (\textbf{B}) Professional 2. Top, cumulative AIVAT-adjusted winnings of AlphaBelief in big blinds over the professional's 6,000 hands in chronological order, with a band of one standard error of the cumulative total at each hand. Bottom, the professional's starting stack on each hand, colored by rule variant.}
\label{fig:sm-chrono}
\end{figure}

Fig.~\ref{fig:sm-chrono} shows AlphaBelief's cumulative adjusted winnings against each professional in chronological order with the professional's starting stack per hand. Because the professionals interleaved the three rule variants at will, stack depth rose and fell repeatedly over the course of play. AlphaBelief's win rate was positive in both the first and the second half of each professional's hands.

\section{Related work}

\looseness=-1 The founding texts of game theory used poker as a worked example \cite{von2007theory,nash1951non}, and researchers later proposed it as an artificial intelligence challenge \cite{billings1998poker,billings2002challenge}. The Annual Computer Poker Competition organized this benchmark \cite{bard2013annual}, and surveys review equilibrium computation in poker \cite{sandholm2010state,sandholm2015solving}. Polaris defeated professionals at two-player limit hold'em, where bet sizes are fixed \cite{1558109.1558310}. Two-player zero-sum sequential games became solvable through the sequence form, a representation that yields linear programs proportional in size to the game tree \cite{koller1996efficient}. Sequence-form linear programming produced the first game-theoretic full-scale poker program \cite{billings2003approximating}. Counterfactual regret minimization (CFR) replaced linear programming \cite{zinkevich2007regret}, building on regret matching, which scales action probabilities with past missed gains \cite{hart2000simple,li2026last,li2026linear}. Monte Carlo CFR \cite{lanctot2009monte,gibson2012generalized,li2026correlated} and variance reduction \cite{schmid2019variance} scaled CFR by sampling tree paths. Researchers solved heads-up (two-player) limit hold'em \cite{bowling2015heads,tammelin2015solving} using CFR+ \cite{tammelin2014solving}, while discounted CFR \cite{brown2019solving,li2026alternation} and regret-based pruning of weak branches \cite{brown2015regret,brown2017reduced} sped it up. AlphaBelief uses CFR as the solver in both self-play training and search at the table.

Two-player no-limit hold'em allows unrestricted bets and exceeds $10^{160}$ decision points \cite{johanson2013measuring}. Information abstraction groups similar hands into buckets through lossless clustering \cite{gilpin2007lossless}, potential-aware clustering \cite{gilpin2007potential,ganzfried2014potential}, and suit isomorphism \cite{waugh2013fast,li2026effective,li2026abstraction}. Studies evaluate these abstractions \cite{johanson2013evaluating} and show that finer buckets can yield weaker full-game strategies \cite{waugh2009abstraction}. Action abstraction restricts bets to a discrete set of sizes and maps off-tree bets onto that set \cite{ganzfried2013action,li2024rl}. Offline solving of abstract games produced the strongest programs of their era \cite{brown2015hierarchical,brown2016baby}. Real-time refinement solves the current subgame, the remaining game tree, via endgame solving \cite{ganzfried2015endgame} and safe subgame solving preserving exploitability bounds \cite{burch2014solving,moravcik2016refining,brown2017safe,li2026agents,li2026safe}. Libratus combined a precomputed abstract strategy called a blueprint with nested safe subgame solving \cite{brown2018superhuman}, and Pluribus paired a blueprint with depth-limited search for six-player play \cite{brown2019superhuman}. Because the abstraction and blueprint assume one fixed configuration of stacks and rules, each new table requires separate offline computation, which AlphaBelief avoids.

AlphaZero established the division of labor between a self-play value function and decision-time search in perfect-information games \cite{doi:10.1126/science.aar6404}. Under hidden information, a situation's value depends on the players' beliefs about each other's cards. DeepStack introduced continual re-solving with value networks over public states and hand distributions \cite{moravvcik2017deepstack}, and Supremus improved both components \cite{DBLP:journals/corr/abs-2007-10442}. ReBeL trained its value network by self-play with search over public belief states, which pair the public state with each player's card distribution \cite{brown2020combining}. ReBeL proved convergence to a Nash equilibrium in two-player zero-sum games. Student of Games unified perfect- and imperfect-information play \cite{schmid2023student}. All of these systems play two-player zero-sum games, whereas AlphaBelief brings the belief route to multiplayer poker and to a distribution over tables.

Two components of AlphaBelief's solver come from earlier work. Before each solve, expected-value pruning drops hand-action pairs with low estimated value \cite{li2025efficient}. A parallel CFR solver then runs each iteration across CPU threads and a GPU in both training and real-time search \cite{li2026real,li2026gpu}.

A second family trains networks to output a strategy directly and plays without search. Neural fictitious self-play trains networks to best-respond to past average play \cite{heinrich2015fictitious,heinrich2016deep}. Deep CFR \cite{brown2019deep} and DREAM \cite{steinberger2020dream} approximate regret with neural networks, while policy-space response oracles iteratively add best-response policies \cite{LanctotZGLTPSG17,li2026interior}. Large-scale self-play reinforcement learning also reached top human level in Stratego \cite{doi:10.1126/science.add4679}, and Cicero paired a language model with planning in Diplomacy \cite{meta2022human,li2026pokerskill}. AlphaBelief belongs to the search-based family and solves the subgame in front of it before every decision for the current stacks, pot, and bet sizes.

Computing a Nash equilibrium is computationally hard even in two-player general-sum games \cite{chen2009settling,daskalakis2009complexity,li2026we}, and no efficient general method is known for multiplayer games. Beyond two players, CFR has no convergence guarantee, yet CFR strategies were competitive in multiplayer poker \cite{gibson2014regret,brown2019superhuman}. Pluribus achieved superhuman multiplayer play without a general equilibrium guarantee \cite{brown2019superhuman}. Because card luck dominates raw poker outcomes, researchers use unbiased variance-reduced estimators to make human matches statistically meaningful \cite{zinkevich2006optimal}. AIVAT reduces variance by subtracting expected luck using action-value estimates \cite{burch2018aivat,li2026av}. Following Pluribus, AlphaBelief targets play that beats professionals and evaluates it with AIVAT with starting stacks redrawn for every hand and three rule variants.
\section{Detailed experimental results}

Each professional played 6,000 hands, yielding 12,000 hands in total. Across the match, we report win rates as the mean and standard error of the AIVAT-adjusted outcome per hand \cite{burch2018aivat}, measured in milli-big-blinds per hand (mbb/hand). One mbb is a thousandth of a big blind. We use a one-tailed $z$-test to evaluate the null hypothesis that AlphaBelief's expected win rate is zero or negative. AlphaBelief's win rate is the amount the professional lost per hand. That amount equals the combined winnings of the five copies. Over all 12,000 hands, AlphaBelief won $97 \pm 38$ mbb/hand ($P = 0.005$).
Table~\ref{tab:sm-pvalues} breaks this overall win rate down across professionals, rule variants, and stack depths, where stack depth is the starting stack in big blinds. The point estimate of the win rate was positive in every subset.

\begin{table}[!ht]
\centering
\caption{\textbf{One-tailed $z$-tests of AlphaBelief's AIVAT-adjusted win rate by subset.}}
\label{tab:sm-pvalues}
\small
\begin{tabular}{@{}llrrrr@{}}
\toprule
 & Subset & Hands & Win rate (mbb/hand) & $z$ & $P$ \\
\midrule
 & All hands & 12,000 & $97 \pm 38$ & 2.56 & 0.005 \\
 & All hands, raw chips & 12,000 & $7 \pm 142$ & & \\
\midrule
\multirow{2}{*}{Opponent}
 & Professional 1 & 6,000 & $82 \pm 42$ & 1.93 & 0.027 \\
 & Professional 2 & 6,000 & $112 \pm 63$ & 1.78 & 0.037 \\
\midrule
\multirow{3}{*}{Rule variant}
 & Cash game & 4,000 & $86 \pm 56$ & 1.54 & 0.061 \\
 & Tournament & 4,000 & $79 \pm 71$ & 1.12 & 0.132 \\
 & Large ante & 4,000 & $125 \pm 69$ & 1.82 & 0.035 \\
\midrule
\multirow{3}{*}{Stack depth}
 & Deep ($>120$ bb) & 4,512 & $132 \pm 69$ & 1.92 & 0.027 \\
 & Medium (50 to 120 bb) & 5,630 & $82 \pm 57$ & 1.43 & 0.077 \\
 & Short ($<50$ bb) & 1,858 & $56 \pm 40$ & 1.39 & 0.082 \\
\bottomrule
\end{tabular}
\end{table}

Beyond win rates, Table~\ref{tab:sm-postflop} tracks how all 12,000 match hands progressed under each rule variant. The table reports how often hands ended before the flop and how often an all-in, a wager of a player's entire stack, closed the betting before the flop. It also reports player counts when betting reached the flop. For comparison, the final row gives the same statistics for 10,000 released hands from the Pluribus matches against five humans \cite{brown2019superhuman}. Those matches were a six-player cash game with all stacks fixed at 100 big blinds on every single hand of the matches.

\begin{table}[!ht]
\centering
\caption{\textbf{Progression of hands by rule variant.} The first three percentage columns split hands by how betting ended before the flop. The last five columns cover only hands with post-flop betting.}
\label{tab:sm-postflop}
\small\setlength{\tabcolsep}{4pt}
\begin{tabular}{@{}lrrrrrrrrr@{}}
\toprule
 & & Folded out & Pre-flop & Post-flop & \multicolumn{5}{c}{Players at the flop (\%)} \\
\cmidrule(lr){6-10}
Variant & Hands & pre-flop (\%) & all-in (\%) & betting (\%) & 2 & 3 & 4 & 5 & 6 \\
\midrule
Cash game & 4,000 & 41.8 & 1.9 & 56.4 & 87.2 & 12.1 & 0.7 & 0 & 0 \\
Tournament & 4,000 & 34.4 & 3.5 & 62.1 & 79.3 & 19.6 & 1.1 & 0.0 & 0 \\
Large ante & 4,000 & 25.5 & 16.3 & 58.2 & 36.4 & 24.5 & 26.4 & 11.1 & 1.5 \\
\midrule
Pluribus matches & 10,000 & 46.6 & 0.6 & 52.8 & 89.6 & 9.7 & 0.7 & 0 & 0 \\
\bottomrule
\end{tabular}
\end{table}

The cash game, the tournament-style structure, and the Pluribus matches all yield mostly two-player play after the flop. In those settings, four or more players contest roughly one flop in a hundred. The large ante, a payment into the pot before the deal, produces a markedly different game. Under that rule, four or more players reach the flop in 39 percent of the hands with post-flop betting. In a further 16 percent of all hands, an all-in closes the betting before the flop. The large ante therefore far more often produces post-flop play among three or more players at the flop.

\section{Pre-flop strategies across tables}

\begin{figure}[!ht]
\centering
\includegraphics[width=0.80\textwidth]{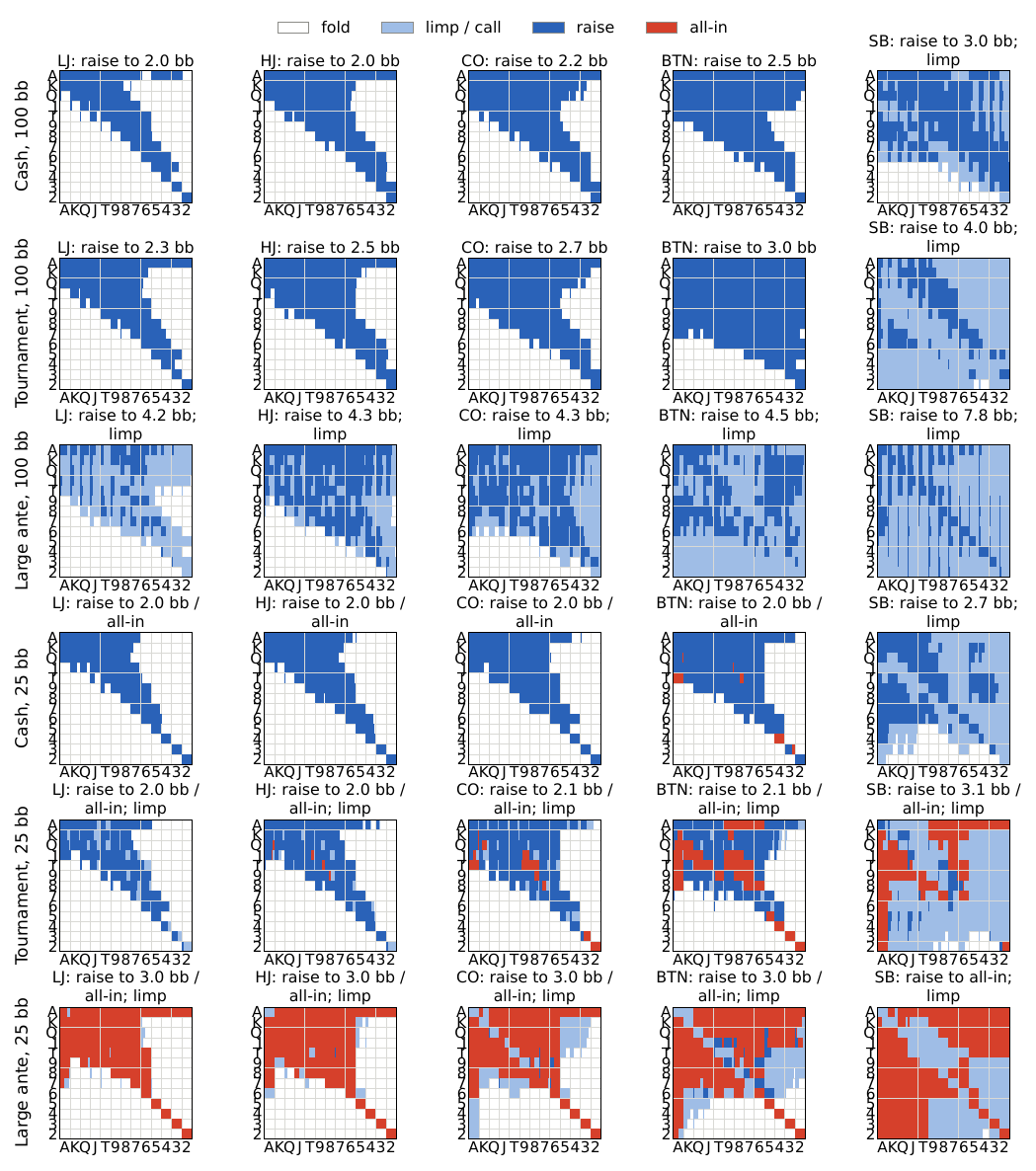}
\caption{\textbf{Opening ranges by position and table.} Each row is one
table and each panel one position after every earlier seat has folded. Colors
as in Fig.~5C of the main text.}
\label{fig:sm-open}
\end{figure}

\begin{figure}[!ht]
\centering
\includegraphics[width=\textwidth]{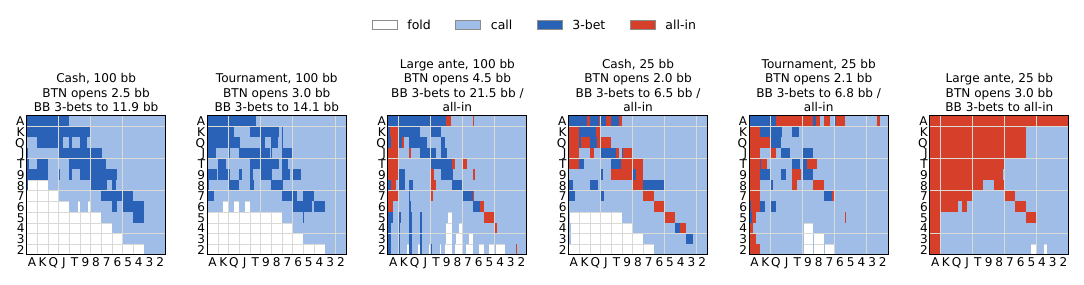}
\caption{\textbf{Big-blind response to the button's smallest opening raise.} Each panel is
one table, with every seat before the button and the small blind folded. The button
raises to the amount shown.}
\label{fig:sm-bbdef}
\end{figure}

We examine how play adapts across tables by analyzing the strategy AlphaBelief computes at the opening decisions of a hand for each of the 169 starting-hand types, up to suit symmetry. We solve each table of a stated rule and stack configuration using the search from the matches. Within every chart, we divide each cell horizontally in proportion to the probability of folding (white), calling or limping (light blue), raising (blue), and moving all-in (red). Limping means calling the big blind without raising. Across settings of rules and effective stacks, Fig.~\ref{fig:sm-open} plots opening play for the five positions before the big blind when earlier seats fold. Under those same settings, Fig.~\ref{fig:sm-bbdef} shows the big blind's defense after the button makes its smallest raise and everyone else folds. The button is the seat that acts last after the flop.

At stacks of 25 and 100 big blinds, the large ante reshapes opening ranges. Under the large ante, limping enters the strategy from every position. Under the large ante at 100 big blinds, opening raises grow to more than four big blinds. In the cash game, opening raises remain between roughly two and three big blinds, and only the small blind ever limps at all.

One short stack changes the play of every other seat. Fig.~5C of the main text compares a table where every player holds 100 big blinds with a table where the big blind holds 10 big blinds and the other five seats hold 100. When the big blind holds 10 big blinds, earlier positions open fewer speculative hands. Speculative hands are modest starting hands played in hopes of hitting a strong flop. A short big blind can reraise all-in and leaves little room for post-flop play. A strategy precomputed for a table where everyone holds 100 big blinds therefore does not fit the second table.

\end{document}